\documentclass{paperstyle}
\usepackage[utf8]{inputenc}
\usepackage{amsmath,amssymb,mathtools,amsthm}
\usepackage{algorithm,algorithmic}
\usepackage[textsize=tiny]{todonotes}
\theoremstyle{plain}

\theoremstyle{definition}

\theoremstyle{remark}

\renewcommand{\authorfont}{\fontfamily{ptm}\fontseries{m}\fontsize{11}{13}\selectfont}
\renewcommand{\authorformat}[2][]{\mbox{\authorfont #2\textsuperscript{#1}}}
\renewcommand{\affiliationfont}{\fontfamily{ptm}\fontseries{m}\fontsize{9}{11}\selectfont}
\renewcommand{\affiliationformat}[2][]{\mbox{\affiliationfont\textsuperscript{\ensuremath{#1}}#2}}

\usepackage{needspace}

\title{MARPLE: Large Language Models Are Scalable\\Robot Policy Learners}
\author[1,2,3]{Shijie Lian}
\author[4,3]{Dongnan Gui}
\author[5,2,3]{Bin Yu}
\author[6,2,3]{Zhaolong Shen}
\author[7,3]{Xiaopeng Lin}
\author[4,3]{Zheng Chang}
\author[8,3]{Jiazhen He}
\author[9,2,3]{Changti Wu}
\author[10,2,3]{Yao Zhang}
\author[11,2,3]{Haishan Liu}
\author[3]{Kai Hu}
\author[3]{Yichao Du}
\author[3]{Mao Zhang}
\author[3]{Zhirui Zhang}
\author[1,12]{Laurence Tianruo Yang}
\author[2]{Jingdong Wang}
\author[2,13,3]{Kai Chen}

\affiliation[1]{HUST}
\affiliation[2]{ZGCA}
\affiliation[3]{DeepCybo}
\affiliation[4]{USTC}
\affiliation[5]{HIT}
\affiliation[6]{BUAA}
\affiliation[7]{HKUST(GZ)}
\affiliation[8]{THU}
\affiliation[9]{ECNU}
\affiliation[10]{WHU}
\affiliation[11]{NJU}
\affiliation[12]{ZZU}
\affiliation[13]{ZGCI}

\hypersetup{
  pdftitle={MARPLE: Large Language Models Are Scalable Robot Policy Learners},
  pdfauthor={\authorlist}
}

\abstract{%
Multimodal large language models (MLLMs) have shown great potential for learning robot manipulation skills directly from expert demonstrations. However, scaling this approach across embodiments presents several challenges, including heterogeneous action spaces, redundant supervision in dense trajectories, and the computational cost of autoregressive action generation.
We introduce \textbf{MARPLE}, a unified framework for learning robot policies through next-waypoint prediction. MARPLE uses \emph{synchronous Euclidean distance} (SED) to select waypoints that preserve the timing of demonstrated motions. By expressing absolute end-effector poses and joint targets as numerical text, MARPLE can learn jointly from robot demonstrations and vision-language data using the model's native vocabulary and language modeling head. At inference, \emph{Previous-Action Drafting} (PAD) reuses tokens from the previous action for speculative decoding without additional training or a separate draft model.
After three epochs of joint fine-tuning, a single 27B model achieves success rates of 93.5\% on LIBERO, 76.4\% on RoboTwin Clean, and 55.8\% on RoboCasa-GR1. PAD accelerates action generation by up to $8.95\times$. At 9B, a jointly trained policy outperforms specialists on all five evaluations, with a mean gain of 2.1 percentage points. Adding 3B tokens of real-world demonstrations and vision-language data improves all five scores further, bringing the mean gain over specialists to 4.3 points.%
}

\begin{document}
\maketitle
\begingroup
\renewcommand{\thefootnote}{}
\footnotetext[0]{Work done during an internship at DeepCybo.}
\endgroup

\section{Introduction}

Multimodal large language models (MLLMs) such as GPT-6 Astra can reason about spatial relationships and plan complex manipulation tasks~\citep{spar}. Robot-use agents (RUAs) translate these plans into actions by writing control programs~\citep{openrua} or calling tools for perception and control~\citep{roboharness}. They use visual feedback to detect errors and revise their plans. Repeated rounds of reasoning and tool use, however, can delay the next action~\citep{fastrua}.

Through practice, people learn to perform familiar movements with little deliberation. We hypothesize that MLLMs can similarly acquire manipulation skills directly from expert demonstrations. Datasets such as Open X-Embodiment~\citep{openx} and DROID~\citep{droid} provide demonstrations across diverse robots, tasks, and environments. \emph{How can we use these demonstrations to train a single MLLM to control a wide range of robots efficiently?}

\begin{figure}[!t]
  \normalsize
\renewcommand{\bffont}{\normalsize}
\captionsetup{font=normalsize,skip=5pt,singlelinecheck=false}
\noindent
\begin{minipage}[t]{.538\linewidth}
  \vspace{0pt}
  \centering
\begingroup
\normalsize
\definecolor{timingBlue}{HTML}{155A8B}
\definecolor{timingRust}{HTML}{A0411F}
\definecolor{timingGrey}{HTML}{535962}
\begin{tikzpicture}[x=1pt,y=1pt,every node/.style={inner sep=0pt,outer sep=0pt,font=\normalfont\normalsize},
    chord/.style={timingGrey,line width=.66pt,dash pattern=on 2.7pt off 1.7pt},
    trace/.style={line width=.91pt,line join=round},
    guide/.style={black!14,line width=.36pt}]
  \node[anchor=west] at (0,88) {\bfseries (a) DROID (real)};
  \node[anchor=west] at (132,88) {\bfseries (b) RoboDojo (sim.)};
  \node[anchor=west] at (0,66) {\includegraphics[width=253pt]{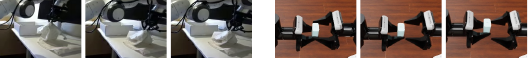}};
  \foreach \x in {15,147}{
    \node[anchor=west,font=\normalfont\footnotesize] at (\x,43) {Distance to endpoint (mm)};
  }
  \newcommand{\timingaxes}[4]{%
    \foreach \v in {0,#1,#2}{
      \draw[guide] (0,\v) -- (1,\v);
      \node[anchor=east] at (-.038,\v) {\v};
    }
    \draw[black!38,densely dotted] (.5,0) -- (.5,#2);
    \draw[timingGrey,line width=.45pt] (0,#2) -- (0,0) -- (1,0);
    \foreach \x/\v in {0/0,.5/#3,1/#4}
      \node[anchor=north,yshift=-3pt] at (\x,0) {\v\,s};
  }
  \begin{scope}[shift={(15,0)},x=96pt,y=.272pt,every node/.append style={font=\normalfont\footnotesize}]
    \timingaxes{60}{120}{0.67}{1.33}
    \draw[chord] (0,125.7369) -- (1,0);
    \draw[timingGrey,line width=.6pt] (.5,4.9669) -- (.5,62.8685);
    \draw[trace,timingBlue] plot[mark=*,mark size=.78pt] coordinates {
      (0,125.7369) (.05,113.5991) (.1,101.0308) (.15,88.0678) (.2,74.4270)
      (.25,61.3179) (.3,47.9819) (.35,35.1652) (.4,22.9344) (.45,11.7456)
      (.5,4.9669) (.55,6.7562) (.6,7.3324) (.65,5.9816) (.7,2.5740)
      (.75,.3104) (.8,.3484) (.85,.4507) (.9,.2495) (.95,.2601) (1,0)};
    \filldraw[draw=white,fill=timingBlue] (.5,4.9669) circle[radius=1.83pt];
    \filldraw[draw=timingGrey,fill=white,line width=.7pt] (.5,62.8685) circle[radius=1.32pt];
    \node[anchor=west,timingGrey] at (.52,90) {$\Delta\,{=}\,$57.9\,mm};
  \end{scope}
  \begin{scope}[shift={(147,0)},x=96pt,y=1.365pt,every node/.append style={font=\normalfont\footnotesize}]
    \timingaxes{12.5}{25}{0.16}{0.32}
    \draw[chord] (0,24.6636) -- (1,0);
    \draw[chord] (0,24.9996) -- (1,0);
    \draw[trace,timingRust] plot[mark=square*,mark size=1pt] coordinates {
      (0,24.6636) (.125,24.6636) (.25,24.6636) (.375,24.6637) (.5,24.6637)
      (.625,17.3718) (.75,9.3234) (.875,.9846) (1,0)};
    \draw[trace,timingBlue] plot[mark=*,mark size=1.18pt] coordinates {
      (0,24.9996) (.125,17.5079) (.25,9.3126) (.375,1.0236) (.5,.1585)
      (.625,.0211) (.75,.0030) (.875,.0011) (1,0)};
    \filldraw[draw=white,fill=timingBlue] (.5,.1585) circle[radius=1.83pt];
    \filldraw[draw=white,fill=timingRust] (.5,24.6637) +(-1.78pt,-1.78pt) rectangle +(1.78pt,1.78pt);
    \node[anchor=east,timingRust] at (.467,20.4) {Left};
    \node[anchor=west,timingBlue] at (.023,4.9) {Right};
  \end{scope}
\end{tikzpicture}%
\endgroup

\end{minipage}\hfill
\begin{minipage}[t]{.435\linewidth}
  \vspace{0pt}
  {\bfseries (c) Position error criteria}\par
  \vspace{4pt}
  \setlength{\tabcolsep}{2pt}
  \renewcommand{\arraystretch}{1.36}
  \begin{tabular*}{\linewidth}{@{\extracolsep{\fill}}lccc@{}}
    \toprule
    Method & \shortstack{\strut Path\\\vphantom{h}shape} & \shortstack{\strut Shared progress\\\vphantom{h}across hands} & \shortstack{\strut Time\\\vphantom{h}alignment} \\
    \midrule
    SPAR-style & $\checkmark$ & --- & --- \\
    AWE-style & $\checkmark$ & $\checkmark$ & --- \\
    SED (ours) & $\checkmark$ & $\checkmark$ & $\checkmark$ \\
    \bottomrule
  \end{tabular*}
\end{minipage}
\caption{\emph{Timing in robot demonstrations.} Panels (a) and (b) show the distance to the final hand position in millimetres for measured motion (solid) and linear interpolation (dashed). In (a), $\Delta$ is the difference between these distances at 0.67\,s. Panel (c) compares position error criteria.}
\label{fig:trajectory-timing}

\end{figure}

Many vision-language-action models (VLAs) adapt pretrained vision-language models (VLMs) to robot control through specialized action representations~\citep{openvla}, prediction heads, or generative modules~\citep{rdt,pi0}. RT-2~\citep{rt2} encoded discretized actions as tokens. More recently, VLA-0~\citep{vla0}, EASG~\citep{easg}, SPAR~\citep{spar}, and the concurrent work RoLT~\citep{rolt} have explored generating actions directly as text. We use the term \emph{VLM as Policy} (VaP) for approaches that generate robot commands using a VLM's native vocabulary and language modeling head. Because language models handle variable-length sequences, a single model can predict commands of different dimensions and answer visual questions under the same next-token prediction objective.

Despite these promising advances, scaling VaP to diverse robotic embodiments presents three key challenges. First, robots differ in their kinematics, degrees of freedom, and control interfaces, making it difficult to unify their action representations while preserving their physical meaning. Second, densely sampled robot demonstrations contain substantial redundancy, yet simply subsampling them at uniform intervals risks losing important details of the demonstrated motions. Third, representing high-dimensional continuous actions as text can require hundreds of tokens, making autoregressive generation computationally expensive.

To address these challenges, we introduce \textbf{MARPLE}, a unified framework for learning robot policies through standard language modeling. Given a task instruction, camera images, and the current robot state, MARPLE predicts the next absolute waypoint as numerical text. We use a common spatial convention for end-effector poses while retaining each robot's native joint coordinates. A short description of the robot and its control interface specifies how to interpret the numbers.

The temporal continuity of robot motion offers opportunities to reduce both training and inference costs. For training, we formulate waypoint selection as a time-aware trajectory simplification problem. Even along a nearly straight path, a gripper may cover most of the distance in the first half of a movement (Figure~\ref{fig:trajectory-timing}). To preserve changes in speed and the relative timing of the two hands, we select a compact set of waypoints by bounding the synchronous Euclidean distance (SED)~\citep{meratnia} between the demonstrated and reconstructed motions at each recorded timestamp. Each training example pairs the observation at one waypoint with the absolute target at the next.

Even after waypoint selection, consecutive commands often share many digits. When only one arm moves, for example, all the tokens describing the other arm's target can remain unchanged. We exploit this repetition at inference with \textbf{Previous-Action Drafting} (PAD). The policy uses its previous command as a draft for speculative decoding~\citep{leviathan2023speculative} and verifies the proposed tokens in parallel using the latest observation. PAD requires no additional training, separate draft model, or auxiliary prediction head.

We evaluate MARPLE on LIBERO~\citep{libero}, RoboTwin 2.0~\citep{robotwin}, and RoboCasa-GR1~\citep{gr1bench}, covering single-arm, bimanual, and dexterous humanoid manipulation. After three epochs of joint fine-tuning, a single MARPLE-27B checkpoint controls all three robots. In a controlled 9B comparison on RoboTwin, SED yields higher mean success than either geometric criterion in Figure~\ref{fig:trajectory-timing}(c) at matched waypoint counts. When we train across embodiments at 9B, the joint policy outperforms the corresponding specialist on all five evaluations. Training on an additional 3B tokens of real-world demonstrations and vision-language data improves all five scores again, bringing the mean gain over the specialists to 4.3 percentage points.

\Needspace{10\baselineskip}
We make three contributions.
\begin{enumerate}[beginpenalty=10000,leftmargin=*,label=\textbf{\arabic*.},itemsep=3pt,topsep=4pt,parsep=0pt]
  \item We introduce MARPLE, which learns policies across heterogeneous action spaces without adding action tokens or specialized prediction heads.
  \item We exploit motion continuity to reduce redundant supervision through time-aware waypoint selection and to accelerate action generation by up to $8.95\times$ with PAD.
  \item We show that a single 9B policy benefits from cross-embodiment training and improves further with more diverse robot and vision-language data.
\end{enumerate}

\section{Related Work}

\subsection{Vision-Language Models as Robot Policies}

Vision-language models can control robots through several interfaces. In tool-based systems, an agent harness connects model outputs to perception and control routines and returns feedback to the model~\citep{xia2026harnesses}. Vision-language-action models (VLAs) learn to predict actions from demonstrations. RT-2~\citep{rt2} and OpenVLA~\citep{openvla} discretize actions and predict the resulting tokens autoregressively. Continuous policies such as $\pi_0$~\citep{pi0}, $\pi_{0.5}$~\citep{pi05}, and GR00T N1~\citep{groot} use flow matching to generate actions, while DreamZero~\citep{dreamzero} jointly predicts actions and future video.

A central question is how the capabilities of a pretrained VLM carry over to manipulation. VLM4VLA~\citep{vlm4vla} studies how the choice of backbone affects policy learning, and LangForce~\citep{LangForce_2026_arXiv} examines how policies use language when visual observations alone are predictive of the task. ChatVLA~\citep{chatvla}, ChatVLA-2~\citep{chatvla2}, and TwinBrainVLA~\citep{twinbrain} explore how to retain multimodal understanding while learning robot control.

The \emph{VLM as Policy} (VaP) approach uses the VLM's own language modeling head to generate commands as text. VLA-0~\citep{vla0} represents action chunks as sequences of integers. EASG~\citep{easg} grounds the action coordinates by projecting the tool frame onto wrist images. PEAR~\citep{pear} uses reinforcement learning in simulation to train a reasoning model to predict end-effector targets. Concurrent work on RoLT~\citep{rolt} explores text-based control with sparse actions and observations from two time steps. We study whether training one such policy on robots with different control interfaces improves performance on each robot relative to training separate policies.

\Needspace{5\baselineskip}
\subsection{Cross-Embodiment Policy Learning}

The Open X-Embodiment Collaboration~\citep{openx} demonstrated positive transfer across robots with RT-X. Octo~\citep{octo} showed how a generalist policy pretrained on diverse demonstrations can adapt to new sensors and action spaces. A key design choice is what to share across embodiments. HPT~\citep{hpt} connects embodiment-specific input modules and task-specific heads through a shared transformer, while RDT-1B~\citep{rdt} assigns physical quantities from different robots to corresponding coordinates in a unified action vector.

Joint and Cartesian coordinates capture complementary information about the same motion. Implicit Kinematic Policies~\citep{ikp} incorporate a differentiable kinematic chain into the policy to evaluate actions in both spaces. For text-based pre-training, SPAR~\citep{spar} converts demonstrations from multiple robots into end-effector displacements relative to the measured pose ($\Delta$EEF). MARPLE additionally explores paired supervision in absolute joint and end-effector spaces, connecting embodiment-specific kinematics with shared spatial representations through forward kinematics.

\Needspace{5\baselineskip}
\subsection{Efficient Action Generation}

The cost of autoregressive control depends on both the number of tokens per action and the number of tokens a model can generate in one forward pass. FAST~\citep{fast} compresses action sequences in the frequency domain. ActionCodec~\citep{actioncodec}, ActionPiece~\citep{actionpiece}, and X-Tokenizer~\citep{xtoken} study how action representations affect policy optimization, the preservation of physical relationships, and alignment with multimodal features. OAT~\citep{oat} supports reconstruction from token prefixes, and ActionCodec2~\citep{actioncodec2} allows execution to begin before a full action chunk has been decoded.

Speculative decoding~\citep{leviathan2023speculative} increases the number of tokens generated per forward pass by verifying multiple candidates in parallel. Spec-VLA~\citep{specvla} relaxes the acceptance criterion for nearby action bins. Other approaches train a lightweight draft model~\citep{vspark} or retrieve candidate sequences from the interaction history through suffix-tree speculation~\citep{spar}. MARPLE exploits a regularity of absolute targets written as text. Consecutive commands often share leading digits, and a stationary arm can contribute an entire block of matching coordinates. \emph{Previous-Action Drafting} (PAD) reads candidates directly from the corresponding token positions in the previous command. After a correction, drafting resumes at the next position, so an early mismatch still allows reuse of later coordinates. PAD uses exact token matching and requires no separate draft model or additional training.

\section{Method}

MARPLE learns a single mapping from multimodal observations to text. The same parameters generate end-effector targets, joint angles, and answers to visual questions. We describe the shared interface, how we sample training targets, and how we accelerate action generation.

\subsection{Unified Action Modeling through Language Modeling}
\label{sec:control}

We formulate robot control as conditional language modeling. At each decision step, the policy receives a task instruction, visual observations, the current robot state, and a brief natural language description of the robot and its control interface. This description specifies the robot type, arm configuration, action representation (Joint or EEF), reference frames, and gripper conventions. Given these inputs, the policy predicts the next absolute motion target as numerical text.

\textbf{Action representations.}
Robot embodiments differ in their degrees of freedom, kinematic structures, and control interfaces. We retain each robot's native joint coordinates while adopting a common spatial convention for absolute end-effector (EEF) poses. In joint space, actions specify the desired joint configurations and, where applicable, gripper openings. In EEF space, we express the pose of each end effector relative to the arm base or the torso supporting both arms, with the coordinate axes pointing forward, left, and upward. Each arm is represented by a position $p\in\mathbb{R}^3$ in meters, a unit quaternion $q\in\mathbb{R}^4$, and a gripper opening $g\in[0,1]$, where zero denotes fully closed and one fully open. This convention provides a shared geometric description of motion across embodiments while preserving their individual kinematic configurations through the joint representation.

\textbf{Absolute motion targets.}
We use absolute targets in both action spaces. For a robot $r$, an absolute joint configuration $u$ directly determines the corresponding end-effector pose through forward kinematics, $T=\operatorname{FK}_r(u)$. This relationship connects embodiment-specific joint configurations with a common Cartesian representation of motion. Absolute targets also decouple the representation of a destination from the starting configuration of a motion segment. For example, reaching a height of 6\,cm from 14\,cm or 10\,cm requires different displacements, yet both movements share the same absolute target. This property is particularly useful for learning from demonstrations with variable prediction intervals, as we discuss in Section~3.2.

\textbf{Shared learning objective.}
We serialize each absolute action as a flat sequence of decimal numbers with a fixed field order and four decimal places. The resulting text is tokenized using the VLM's native tokenizer. Let $x$ denote the multimodal input and $y=(y_1,\ldots,y_L)$ the resulting token sequence. We optimize the standard next-token prediction objective
\[
    \mathcal{L}(\theta)
    =-\mathbb{E}_{(x,y)\sim\mathcal{D}}
    \left[\sum_{m=1}^{L}\log p_\theta(y_m\mid x,y_{<m})\right].
\]
Since language models naturally accommodate variable-length sequences, the same language modeling head can generate commands of different dimensionalities across embodiments. Robot demonstrations and general vision-language data can therefore be trained jointly using a shared architecture, vocabulary, and learning objective, without introducing dedicated action heads or additional action tokens.

\Needspace{7\baselineskip}
\subsection{Time-Aware Waypoint Selection}

We formulate waypoint selection as a time-aware trajectory simplification problem. To preserve variations in motion speed and the relative timing of multiple end effectors (Figure~\ref{fig:trajectory-timing}), we evaluate reconstruction errors at the original timestamps of the demonstration.

Let $a_k$ denote the absolute action recorded at time $t_k$ for $k=0,\ldots,T$. For endpoints $i<j$, let $\alpha_k=(t_k-t_i)/(t_j-t_i)$ be the elapsed fraction at $t_k$. We compute the synchronous Euclidean distance (SED)~\citep{meratnia} and its maximum over the segment,
\begin{equation}
 \widehat a_{ij}(t_k)=(1-\alpha_k)a_i+\alpha_k a_j,\qquad
 d_{ij}(k)=\big\|a_k-\widehat a_{ij}(t_k)\big\|_2,\qquad
 E(i,j)=\max_{i\le k\le j} d_{ij}(k).
 \label{eq:sed}
\end{equation}
We apply Eq.~\eqref{eq:sed} directly to the 29 joints of RoboCasa-GR1. For the arms $h\in\mathcal H$ in LIBERO and RoboTwin, we linearly interpolate position $p$ (meters) and gripper opening $g\in[0,1]$ at $\alpha_k$. We use shortest-arc spherical linear interpolation (SLERP) for unit quaternions $q$ at the same $\alpha_k$. Since $q$ and $-q$ encode the same rotation, we minimize over both signs for each arm,
\[
 d_{ij}(k)^2 =
 \sum_{h\in\mathcal H}\!\left(
  \lVert p_k^h-\widehat p_k^h\rVert_2^2
  +\min_{\sigma\in\{-1,1\}}\lVert q_k^h-\sigma\widehat q_k^h\rVert_2^2
  +(g_k^h-\widehat g_k^h)^2
 \right).
\]
On all three benchmark datasets, we weight the coordinates equally without rescaling and apply a single tolerance $\varepsilon=0.05$ to the combined error. We retain both endpoints and seek the fewest feasible segments,
\begin{equation}
 \min_{W=(0=w_0<\cdots<w_K=T)} K
 \qquad\text{subject to}\qquad
 E(w_i,w_{i+1})\leq\varepsilon\quad\text{for }i=0,\ldots,K-1.
 \label{eq:objective}
\end{equation}
Each segment costs one prediction and must meet the tolerance at every recorded time.

\smallskip
\noindent
\begin{minipage}[t]{.48\linewidth}
\vspace{0pt}
We solve Eq.~\eqref{eq:objective} as a shortest path problem. Each recorded sample is a vertex. We assign a unit cost to the edge $i\to j$ whenever the interval is feasible. A path from $0$ to $T$ with $K$ edges selects $K+1$ waypoints.

\medskip
Let $C_j$ denote the minimum number of segments needed to reach $j$. The dynamic programming recurrence is
\[
 C_0=0,\qquad C_j=\min_{\substack{0\le i<j\\E(i,j)\le\varepsilon}}(C_i+1).
\]
Algorithm~\ref{alg:waypoints} skips a candidate if $C_i+1$ cannot improve $C_j$. For each remaining candidate, we stop as soon as a sample violates the tolerance. Whenever we improve $C_j$, we store $i$ as its predecessor $p_j$. Tracing these links back from $T$ recovers the selected waypoints.
\end{minipage}\hfill
\begin{minipage}[t]{.48\linewidth}
\vspace{0pt}
\setlength{\intextsep}{0pt}
\begin{algorithm}[H]
\caption{Time-aware waypoint selection}
\label{alg:waypoints}
\small
\renewcommand{\textbf}[1]{{\bfseries #1}}
\renewcommand{\algorithmiccomment}[1]{\textcolor[HTML]{17684F}{$\triangleright$ #1}}
\begin{algorithmic}
  \STATE \textbf{Input} Samples $(t_k,a_k)_{k=0}^{T}$, tolerance $\varepsilon$
  \STATE $C_0 \gets 0,\quad C_1,\ldots,C_T \gets \infty$
  \FOR{$j=1,\ldots,T$}
    \FOR{$i=0,\ldots,j-1$}
      \STATE \textbf{if} $C_i+1 \ge C_j$ \textbf{then continue} \hfill\COMMENT{Prune by cost.}\kern2pt
      \STATE $e\gets 0$ \hfill\COMMENT{Maximum SED so far.}\kern2pt
      \FOR{$k=i+1,\ldots,j-1$}
        \STATE $\alpha \gets (t_k-t_i)/(t_j-t_i)$
        \STATE $\widehat a\gets\operatorname{Interp}(a_i,a_j,\alpha)$ \hfill\COMMENT{Reconstruct at $t_k$.}\kern2pt
        \STATE $e\gets\max\{e,\operatorname{dist}(a_k,\widehat a)\}$
        \STATE \textbf{if} $e>\varepsilon$ \textbf{then break}
      \ENDFOR
      \STATE \textbf{if} $e\le\varepsilon$ \textbf{then} $C_j\gets C_i+1,\quad p_j\gets i$
    \ENDFOR
  \ENDFOR
  \STATE \textbf{return} $\operatorname{Reverse}(T,p_T,\ldots,0)$
\end{algorithmic}
\end{algorithm}
\end{minipage}

\Needspace{7\baselineskip}
\begin{samepage}
\textbf{From waypoints to training examples.}
From $K+1$ waypoints we obtain $K$ examples per representation. Each example pairs the multimodal input $x_{w_r}$ at the start of a segment with the text representation of the absolute target at $w_{r+1}$,
\begin{equation}
  \mathcal{D}_{\mathrm{robot}} =
  \left\{\big(x_{w_r},\,\operatorname{text}(a_{w_{r+1}})\big)\right\}_{r=0}^{K-1}.
  \label{eq:examples}
\end{equation}
\end{samepage}

The timestamps guide waypoint selection during data preparation. At execution time, the VLM predicts only the next target. The controller determines the duration of the move, interpolates from the current configuration to the target, and actuates the gripper or fingers. The next prediction uses fresh images and the state the robot actually reached.

\subsection{Speculative Decoding with Previous-Action Drafting}
\label{sec:speculative-decoding}

Even after waypoint selection, consecutive absolute actions often share substantial numerical content. A change in one arm may warrant a new waypoint while leaving the entire target of the other arm unchanged. Even when a hand moves, the leading digits of its coordinates often stay the same. With a fixed field order and decimal precision, these repeated values tend to occupy the same token positions.

Previous-Action Drafting (PAD) uses the tokens of the previous command as a draft for the next action. The same policy verifies these tokens in parallel using the latest images and robot state. PAD requires no separate draft model, auxiliary head, or additional training.

\textbf{Drafting and verification.}
We generate the first action autoregressively and cache its tokens. Let $u_{1:L}$ be the previous action and $v_{1:m}$ the prefix already emitted for the current action. While $m<L$, we propose up to $B$ tokens from the corresponding positions of $u$,
\[
   \widetilde{v}_{m+1:m+b}=u_{m+1:m+b}, \qquad b=\min(B,L-m).
\]
The VLM checks the draft in one forward pass and accepts the longest prefix that matches its own predictions. At the first mismatch, it emits its own token and discards the rest of the draft. We update $m$ to count all tokens emitted so far, including any correction. PAD resumes at position $m+1$ of the previous action. Once $m \ge L$, decoding continues autoregressively. Given identical logits, PAD produces exactly the same output as standard greedy decoding, regardless of the draft length $B$.

\begin{figure}[H]
  \centering
  \captionsetup{skip=4pt}
\definecolor{copyText}{HTML}{00583C}
\definecolor{copyPaper}{HTML}{E4F2EB}
\definecolor{editText}{HTML}{803516}
\begingroup
\def\punctM{\texttt{[-}}\def\punctN{\texttt{,-}}\def\punctC{\texttt{,}}\def\punctR{\texttt{]}}
\def\showtok#1{\ifcsname punct#1\endcsname\csname punct#1\endcsname\else#1\fi}
\resizebox{\linewidth}{!}{%
\begin{tikzpicture}[x=1pt,y=-1pt,every node/.style={inner sep=0pt,outer sep=0pt},
  lab/.style={font=\small}, tok/.style={font=\ttfamily\fontsize{9.2}{10}\selectfont}]
\path[use as bounding box] (0,0) rectangle (470,73);
\newcommand{\fieldpair}[2]{%
  \foreach \prev/\curr [count=\i from 0] in {#2} {
    \pgfmathsetmacro{\w}{\i==0 ? 10.4 : 6.39}
    \pgfmathsetmacro{\x}{68+49.15*#1+(\i==0 ? 0 : 10.4+(\i-1)*6.39)}
    \ifx\prev\curr
      \foreach \off in {0,12}{
        \fill[copyPaper] (\x+.16,\y+\off-5.55) rectangle ++(\w-.32,11.1);}
      \def\ink{copyText}
    \else
      \foreach \off in {0,12}{
        \draw[editText,line width=.45pt] (\x+.65,\y+\off+4.1) -- ++(\w-1.30,0);}
      \def\ink{editText}
    \fi
    \node[tok,text=\ink] at (\x+\w/2,\y) {\strut\showtok{\prev}};
    \node[tok,text=\ink] at (\x+\w/2,\y+12) {\strut\showtok{\curr}};}}
\newcommand{\armpair}[2]{%
  \def\y{#1}
  \node[lab,anchor=west,font=\small\itshape] at (0,\y+6) {#2};
  \node[lab,anchor=east] at (64,\y) {Previous};
  \node[lab,anchor=east] at (64,\y+12) {Current};}
\draw[line width=.65pt] (0,0) -- (470,0);
\node[lab] at (12,8) {Arm};
\node[lab] at (47,8) {Action};
\foreach \x/\name in {141.5/Position,313.75/Orientation,437/Gripper}
  \node[lab] at (\x,8) {\name};
\foreach \lo/\hi in {0/65,68/214,217/410,413/470}
  \draw[line width=.35pt] (\lo,15) -- (\hi,15);
\armpair{23.5}{Left}
\fieldpair{0}{M/M,0/0,./.,2/2,9/8,5/2,2/7}
\fieldpair{1}{N/N,0/0,./.,3/3,1/0,3/2,5/9}
\fieldpair{2}{C/C,0/0,./.,9/9,5/9,1/3,8/0}
\fieldpair{3}{C/C,0/0,./.,7/7,1/5,1/2,4/8}
\fieldpair{4}{N/N,0/0,./.,0/0,1/5,0/9,2/2}
\fieldpair{5}{C/C,0/0,./.,0/1,2/4,4/8,5/3}
\fieldpair{6}{C/C,0/0,./.,7/6,0/3,2/8,3/6}
\fieldpair{7}{C/C,1/1,./.,0/0,0/0,0/0,0/0}
\draw[black!45,line width=.3pt] (0,44) -- (470,44);
\armpair{52.5}{Right}
\fieldpair{0}{C/C,0/0,./.,3/3,0/0,6/6,4/4}
\fieldpair{1}{N/N,0/0,./.,3/3,1/1,2/2,8/8}
\fieldpair{2}{C/C,0/0,./.,9/9,4/4,1/1,0/0}
\fieldpair{3}{C/C,0/0,./.,7/7,0/0,3/3,6/6}
\fieldpair{4}{C/C,0/0,./.,0/0,0/0,0/0,0/0}
\fieldpair{5}{C/C,0/0,./.,0/0,0/0,0/0,0/0}
\fieldpair{6}{C/C,0/0,./.,7/7,1/1,0/0,6/6}
\fieldpair{7}{C/C,1/1,./.,0/0,0/0,0/0,0/0,R/R}
\draw[line width=.55pt] (0,73) -- (470,73);
\end{tikzpicture}%
}%
\endgroup
  \caption{\emph{Token reuse across consecutive actions.} Only the left arm's target pose changes. The left gripper command and the entire right-arm target stay the same, so the final 64 tokens match. Green shading marks the 91 matching tokens out of 113, including 58 digits. Underlines mark differences.}
  \label{fig:action-draft}
\end{figure}

\textbf{Resuming after a correction.}
In Figure~\ref{fig:action-draft}, the first mismatch occurs at the fifth token, yet 87 subsequent tokens still match. By resuming drafting at the next token position after each correction, PAD can exploit these later matches. In particular, the final 64 tokens can be verified in just two forward passes with $B=32$.

\Needspace{6\baselineskip}
\section{Experiments}
\label{sec:experiments}

We first compare three ways to train a 9B policy. We then evaluate joint policies at 9B and 27B, measure the training cost of waypoint prediction, and time action generation.

\subsection{Does each robot benefit from joint training?}
\label{sec:transfer}

We start from Qwen3.5-9B and keep waypoint selection and the three-epoch fine-tuning schedule fixed. We compare three independently trained specialists with one policy trained on the combined data. In the third setting, we first train the base model on an additional 3B tokens and then apply the same three epochs of joint fine-tuning. We evaluate each policy on its training embodiments and test zero-shot transfer from LIBERO to LIBERO-Plus~\citep{liberoplus}.

\begin{table}[H]
  \caption{\emph{Training across embodiments at 9B.} All policies are fine-tuned for three epochs. \emph{More Data} denotes an additional 3B tokens of real-world robot demonstrations (2.5B) and vision-language data (0.5B) used before joint fine-tuning. We report the mean success rate across five evaluations and the gain over the preceding row in percentage points.}
  \label{tab:transfer}
  \centering
  \small
  \renewcommand{\arraystretch}{1.14}
  \begin{tabular*}{\linewidth}{@{\extracolsep{\fill}}lcrrrrrrr@{}}
    \toprule
      & & \multicolumn{2}{c}{LIBERO} & \multicolumn{2}{c}{RoboTwin} & RoboCasa & & \\[-2pt]
    \cmidrule(lr){3-4}\cmidrule(lr){5-6}
    Training & Policies & Original & Plus & Clean & Randomized & GR1 & Mean & Gain \\
    \midrule
    Separate & 3 & 90.2 & 75.6 & 53.3 & 50.8 & 37.3 & 61.44 & --- \\
    Joint & 1 & 91.0 & 79.4 & 54.0 & 53.9 & 39.2 & 63.50 & $+2.06$ \\
    Joint + More Data & 1 & \textbf{92.5} & \textbf{80.3} & \textbf{56.8} & \textbf{54.9} & \textbf{44.2} & \textbf{65.74} & $+2.24$ \\
    \bottomrule
  \end{tabular*}
\end{table}

\textbf{Joint training across embodiments.}
The joint model outperforms the corresponding specialist in all five evaluations (Table~\ref{tab:transfer}). On LIBERO, the gain is 0.8 percentage points on the original tasks and 3.8 points on LIBERO-Plus. On RoboTwin, the gain is 0.7 points on Clean and 3.1 on Randomized. GR1 also improves by 1.9 points, even though the other two robots use end-effector targets.

\textbf{Scaling with more embodiments and more data.}
The additional training data comprise 2.5B tokens of real-world robot demonstrations from DROID~\citep{droid}, ABC-130K~\citep{abc130k}, and Galaxea R1-Lite~\citep{galaxea}, together with 0.5B tokens of vision-language data from RefCOCO~\citep{refcoco}, FineVision~\citep{finevision}, and SpatialReasoner~\citep{spatialreasoner}.

We construct paired joint-space and end-effector supervision from real-world demonstrations. Specifically, we select waypoints in absolute joint space using SED and obtain the corresponding EEF poses through forward kinematics. Each motion segment yields two training examples that share the same images, task instruction, and temporal boundaries, with both the state and action expressed in their respective spaces. This procedure produces 1,071,383 pairs of training examples from 26,896 trajectories.

With the additional data, success rates improve on all five evaluations, raising the mean from 63.50\% to 65.74\%. The largest gain occurs on RoboCasa-GR1, where success increases from 39.2\% to 44.2\%.

\subsection{One checkpoint for three embodiments}
\label{sec:joint}

\begin{figure}[!ht]
  \centering
  \captionsetup{skip=5pt}
\definecolor{benchink}{HTML}{28292C}
\definecolor{benchgrid}{HTML}{E7E8EA}
\definecolor{benchgray}{HTML}{979FA5}
\definecolor{benchdark}{HTML}{555F69}
\definecolor{benchnine}{HTML}{6F99BB}
\definecolor{benchmain}{HTML}{DFA12C}
\begin{tikzpicture}[x=1pt,y=1pt,inner sep=0pt,outer sep=0pt,text=benchink]
  \newcommand{\benchfont}[1]{\fontencoding{T1}\fontfamily{phv}\fontseries{b}\fontsize{#1}{6.15}\selectfont}
  \newcommand{\benchpanel}[4]{%
    \def\plotwidth{#2}\def\plotmax{#3}%
    \node[anchor=west,font=\benchfont{7.7}] at (-21,79) {#1};
    \node[rotate=90,font=\benchfont{5.8}] at (-17,29) {Success (\%)};
    \foreach \v in {#4}{
      \draw[benchgrid,line width=.33pt] (0,{58*\v/\plotmax})--(\plotwidth,{58*\v/\plotmax});
      \node[anchor=east,font=\benchfont{5.3}] at (-1.8,{58*\v/\plotmax}) {\v};
    }
    \draw[benchink,line width=.48pt] (0,58)--(0,0)--(\plotwidth,0);}
  \newcommand{\benchbar}[5]{%
    \fill[#4,rounded corners=.6pt] (#1-#2,0) rectangle (#1+#2,{58*#3/\plotmax});
    \node[font=\benchfont{6.3},text=#4!91!black,anchor=south] at (#1,{58*#3/\plotmax+3}) {#3};
    \node[anchor=north,align=center,xscale=.92,font=\benchfont{5.55}] at (#1,-2.6) {#5};}
  \begin{scope}[shift={(21,0)}]
    \benchpanel{(a) LIBERO}{84}{100}{0,25,50,75,100}
    \benchbar{11}{7.2}{90.8}{benchgray}{SPAR\\9B}
    \benchbar{32}{7.2}{87.2}{benchdark}{SPAR\\27B}
    \benchbar{53}{7.2}{91.0}{benchnine}{\scalebox{.86}[1]{MARPLE}\\9B}
    \benchbar{74}{7.2}{93.5}{benchmain}{\scalebox{.86}[1]{MARPLE}\\27B}
  \end{scope}
  \begin{scope}[shift={(133,0)}]
    \benchpanel{(b) RoboTwin 2.0 Clean}{178}{100}{0,25,50,75,100}
    \benchbar{12.5}{7.2}{45.0}{benchgray}{SPAR{\textsubscript{10}}\\9B}
    \benchbar{38}{7.2}{27.0}{benchgray}{SPAR{\textsubscript{10}}\\27B}
    \benchbar{63.5}{7.2}{44.0}{benchgray}{RH-RL\\9B}
    \benchbar{89}{7.2}{70.8}{benchgray}{N-RUA\\9B}
    \benchbar{114.5}{7.2}{72.5}{benchgray}{StarVLA\\FAST}
    \benchbar{140}{7.2}{54.0}{benchnine}{\scalebox{.86}[1]{MARPLE}\\9B}
    \benchbar{165.5}{7.2}{76.4}{benchmain}{\scalebox{.86}[1]{MARPLE}\\27B}
  \end{scope}
  \begin{scope}[shift={(339,0)}]
    \benchpanel{(c) RoboCasa-GR1}{130}{60}{0,20,40,60}
    \benchbar{11}{7.2}{37.0}{benchgray}{\vphantom{X}$\boldsymbol{\pi}_{\mathbf{0.5}}$\\\scalebox{.93}[1]{(StarVLA)}}
    \benchbar{34}{7.2}{39.0}{benchgray}{StarVLA\\FAST}
    \benchbar{56}{7.2}{44.5}{benchgray}{GR00T\\N1.7}
    \benchbar{78}{7.2}{53.8}{benchdark}{VP\\VLA}
    \benchbar{99}{7.2}{39.2}{benchnine}{\scalebox{.86}[1]{MARPLE}\\9B}
    \benchbar{119}{7.2}{55.8}{benchmain}{\scalebox{.86}[1]{MARPLE}\\27B}
  \end{scope}
\end{tikzpicture}
  \caption{\emph{Closed-loop success across three embodiments.} Blue and gold denote MARPLE-9B and MARPLE-27B, respectively. Baselines come from the original papers unless noted. We use SPAR's Co-SFT results after embodied pre-training~\citep[Table~7]{spar}. In (b), SPAR\textsubscript{10} covers ten tasks and all other methods cover 50. RH-RL denotes RoboHarness-RL~\citep{roboharness} and N-RUA denotes Native-RUA~\citep{nativerua}. Our 9B run with SPAR-style selection scores 48.6\% on all 50 Clean tasks (Table~\ref{tab:targets}). In (c), we compare with selected GR1 specialists. StarVLA~\citep{starvla} reports the $\pi_{0.5}$ result and NVIDIA~\citep{gr1bench} reports GR00T N1.7. VP-VLA reports 53.8\%~\citep{vpvla}.}
  \label{fig:benchmark-results}
\end{figure}
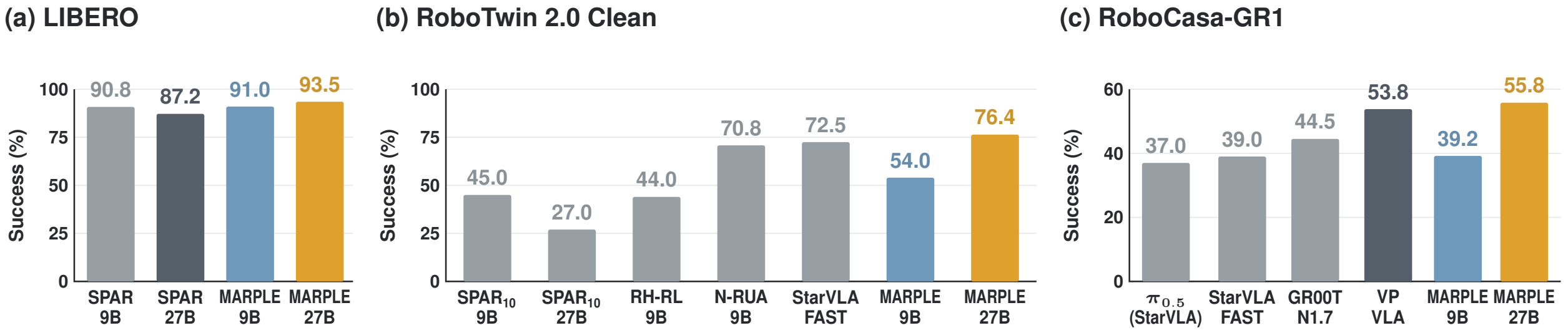

Figure~\ref{fig:benchmark-results} compares the joint policies trained directly from Qwen3.5-9B and Qwen3.8-27B with published results. At both sizes we fine-tune for three epochs on the three robot datasets and general visual data, including RefCOCO. The 9B results correspond to the middle row of Table~\ref{tab:transfer}.

\textbf{Action spaces.}
MARPLE predicts eight values for LIBERO~\citep{libero}, 16 for the two arms in RoboTwin 2.0~\citep{robotwin}, and 29 joint angles for RoboCasa-GR1~\citep{gr1bench}, seven per arm, six per hand, and three for the waist.

\textbf{LIBERO and zero-shot transfer.}
MARPLE-9B and MARPLE-27B achieve 91.0\% and 93.5\% on LIBERO and transfer to LIBERO-Plus at 79.4\% and 80.3\%. With multi-source fine-tuning from the base VLM, SPAR reports 84.83\% at 9B on LIBERO~\citep[Table~8]{spar}. StarVLA-OFT reports 96.6\% after 9.54 epochs~\citep{starvla}. The number and length of examples per epoch vary across methods.

\textbf{Bimanual and dexterous control.}
MARPLE-27B reaches 76.4\% on RoboTwin Clean, 71.6\% on Randomized, and 55.8\% on GR1. We train on both Clean and Randomized demonstrations in all RoboTwin experiments. RoboHarness-RL and Native-RUA train on Clean only~\citep{roboharness,nativerua}. At 27B, the RoboTwin specialist scores 78.8\% on Clean and 72.0\% on Randomized. Its mean of 75.4\% exceeds the joint model's 74.0\% by 1.4 points, reversing the direction of the 9B comparison on this benchmark.

\subsection{How does waypoint selection affect training cost and success?}
\label{sec:targets}

\textbf{Training cost at 27B.}
We fine-tune Qwen3.8-27B on RoboTwin alone. Both runs use the same hardware and pack examples into sequences of up to 32K tokens. For the uniform baseline, we follow StarVLA~\citep{starvla} in sampling a demonstration and then a time step uniformly within it. The baseline predicts eight consecutive actions from that observation. SED pairs each selected observation with the next absolute waypoint.

\begin{table}[H]
  \caption{\emph{Training cost and success on RoboTwin Clean at 27B.} We count examples and optimizer updates over one epoch for uniform sampling and three epochs for SED. We round example counts to the nearest million.}
  \label{tab:budget}
  \centering
  \small
  \renewcommand{\arraystretch}{1.16}
  \begin{tabular*}{\linewidth}{@{\extracolsep{\fill}}lrrrr@{}}
    \toprule
    Training recipe & Examples seen & Updates & Training time & Clean (\%) \\
    \midrule
    Uniform sampling with 8-action chunks & 5M & 3,858 & 29\,h 18\,min & 60.4 \\
    MARPLE with SED and next-waypoint prediction & {\bfseries 3M} & {\bfseries 1,083} & {\bfseries 9\,h 19\,min} & {\bfseries 78.8} \\
    \bottomrule
  \end{tabular*}
\end{table}

Three epochs with SED take 9\,h 19\,min versus 29\,h 18\,min for one epoch of uniform sampling ($3.14\times$ speedup). The waypoint recipe uses 71.9\% fewer updates and achieves 18.4 percentage points higher success (Table~\ref{tab:budget}).

\textbf{Comparing waypoint placement at 9B.}
Waypoint methods~\citep{awe,spar} differ in how many targets they select and where they place them. To include intermediate observations from long motions in training, we limit the gap between waypoints to eight frames ($j-i\leq 8$) for all three criteria. To isolate placement, we use SED (Eq.~\eqref{eq:objective}) to set $K$ for each demonstration and match that count across criteria.

At fixed $K$, a first dynamic programming pass minimizes the largest per-frame error. A second breaks ties by minimizing the sum of squared errors over all frames. Only the position term varies. All three use $\alpha_k$ for shortest-arc SLERP of orientations and linear interpolation of gripper openings.

\begin{table}[H]
  \caption{\emph{RoboTwin success (\%) at matched waypoint counts.} Each Qwen3.5-9B policy trains on RoboTwin alone for three epochs over roughly 1M pairs. The mean weights Clean and Randomized equally.}
  \label{tab:targets}
  \centering
  \small
  \renewcommand{\arraystretch}{1.14}
  \begin{tabular*}{\linewidth}{@{\extracolsep{\fill}}llrrr@{}}
    \toprule
    Selection rule & Position interpolation fraction & Clean & Randomized & Mean \\
    \midrule
    SPAR-style~\citep{spar} & Separate projection for each hand & 48.60 & 47.36 & 47.98 \\
    AWE-style~\citep{awe} & Shared projection in 6D position space & 43.60 & 49.80 & 46.70 \\
    SED (ours) & Elapsed fraction of the segment duration & {\bfseries 53.30} & {\bfseries 50.80} & {\bfseries 52.05} \\
    \bottomrule
  \end{tabular*}
\end{table}

All three policies predict the next absolute target for both hands. SED improves mean success by 4.07 percentage points over SPAR-style selection and 5.35 over AWE-style selection (Table~\ref{tab:targets}).

\subsection{How much faster can we decode the next action?}
\label{sec:latency}

We compare autoregressive decoding (AR) with PAD (Section~\ref{sec:speculative-decoding}) on identical hardware. We time only action generation, excluding sensing and motion.

With our default draft length of $B=32$, PAD is $3.04\times$ faster than AR on LIBERO, $8.95\times$ faster on RoboTwin Clean, and $5.74\times$ faster on RoboCasa-GR1 (Table~\ref{tab:decoding}). This setting gives the lowest median latency on the first two benchmarks and comes within 4\% of the minimum on GR1.

\begin{table}[H]
  \caption{\emph{Latency and task success with AR and PAD.} All runs use the same jointly trained MARPLE-27B checkpoint (Section~\ref{sec:joint}). Open-loop rate (Hz) is the inverse of median latency in seconds. Passes are averaged per action.}
  \label{tab:decoding}
  \centering
\small
\setlength{\tabcolsep}{4pt}
\renewcommand{\arraystretch}{1.15}
\newcommand{\speed}[1]{%
  \begin{tikzpicture}[x=8.6pt,y=1pt,baseline=-.4ex]
    \fill[black!5] (0,-2.65) rectangle (9,2.65);
    \ifdim #1pt=1pt \fill[black!37] (0,-2.65) rectangle (#1,2.65);
    \else \fill[accentblue!75] (0,-2.65) rectangle (#1,2.65);\fi
  \end{tikzpicture}\quad $#1\times$}
\begin{tabular*}{\linewidth}{@{\extracolsep{\fill}}llrrrrl@{}}
  \toprule
  Benchmark & Draft $B$ & Success (\%) & Median (ms) & Hz & Passes & Speedup \\
  \midrule
  LIBERO & AR & 93.3 & 2,300 & 0.43 & --- & \speed{1.00} \\
         & 10 & 93.5 & 780 & 1.28 & 15.08 & \speed{2.95} \\
         & 32 & 93.5 & 757 & 1.32 & 13.23 & \speed{3.04} \\
  \midrule
  RoboTwin Clean & AR & 76.4 & 4,366 & 0.23 & --- & \speed{1.00} \\
           & 10 & 76.3 & 691 & 1.45 & 15.88 & \speed{6.32} \\
           & 32 & 76.4 & 488 & 2.05 & 10.60 & \speed{8.95} \\
  \midrule
  RoboCasa-GR1 & AR & 55.3 & 7,962 & 0.13 & --- & \speed{1.00} \\
               & 10 & 55.8 & 2,293 & 0.44 & 54.18 & \speed{3.47} \\
               & 32 & 55.8 & 1,388 & 0.72 & 27.77 & \speed{5.74} \\
               & 48 & 55.5 & 1,338 & 0.75 & 25.71 & \speed{5.95} \\
  \bottomrule
\end{tabular*}

\end{table}

\textbf{Draft length.}
Increasing $B$ from 10 to 32 saves 23\,ms on LIBERO, 203\,ms on RoboTwin, and 905\,ms on GR1. On GR1, verification passes fall from 54.18 to 27.77 per action. Increasing $B$ to 48 saves only another 50\,ms.

\textbf{Why command length alone is insufficient.}
At $B=32$, a 16-value RoboTwin action takes 10.60 passes on average, fewer than the 13.23 for an eight-value LIBERO action. When one arm stays still, the VLM can verify many of its coordinates in a single pass (Figure~\ref{fig:action-draft}).

\textbf{Task success.}
On RoboTwin Clean, $B=32$ cuts median latency from 4,366 to 488\,ms at 76.4\% success. Differences from AR range from $-0.1$ to $+0.5$ points across all settings and may reflect simulator randomness or floating-point variation.

\section{Conclusion}

MARPLE uses one language modeling head to control three robots in their own action spaces. At 9B, joint training improves performance across all five evaluations, with further gains from additional real-world robot demonstrations and vision-language data. Together these changes raise success by 2.3 points on LIBERO and 6.9 points on RoboCasa-GR1. At 27B the RoboTwin specialist retains a 1.4-point advantage. Time-aware waypoint selection and PAD make this shared text interface more efficient to train and run.

\section{Limitations and Future Work}

\textbf{Training and transfer.}
Our experiments demonstrate consistent gains from additional training data at the 9B scale. We are currently extending these experiments to MARPLE-27B with larger and more diverse collections of robot demonstrations and vision-language data. We also plan to systematically investigate how robot policy learning scales with model size, data volume, and embodiment diversity, and evaluate transfer to previously unseen embodiments.

\textbf{Deployment and planning.}
We evaluate in simulation and time only action generation. On physical robots, we plan to measure the full delay from observation to motion and study tracking errors during contact. We will also test whether reasoning about upcoming steps helps the policy choose an initial grasp that leaves room for a later handover.

\clearpage
\setlength{\bibsep}{2.8pt plus 0.5pt minus 0.6pt}
\bibliographystyle{plainnat}
\bibliography{custom}
\end{document}